\documentclass{article}

\usepackage{microtype}
\usepackage{graphicx}
\usepackage{subcaption}
\usepackage{booktabs} 
\usepackage{float}
\usepackage{tabularx}

\usepackage{hyperref}
\usepackage{multirow}

\usepackage[preprint]{icml2026}

\usepackage{amsmath}
\usepackage{amssymb}
\usepackage{mathtools}
\usepackage{amsthm}

\usepackage[capitalize,noabbrev]{cleveref}

\usepackage{booktabs}
\usepackage{xcolor}
\usepackage{pifont}
\usepackage{colortbl}

\newcommand{\cmark}{\ding{51}}
\newcommand{\xmark}{\ding{55}}
\newcommand{\method}{P2P--ReID}
\newcommand{\methodlong}{Pixels-to-Priors for VI--ReID}
\ifdefined\reviewmode
  \newcommand{\chuan}[1]{\textcolor{magenta}{[chuan: #1]}}
  \newcommand{\li}[1]{\textcolor{blue}{[li: #1]}}
  \newcommand{\xiao}[1]{\textcolor{cyan}{[xiao: #1]}}
  \newcommand{\peng}[1]{\textcolor{green!50!black}{[peng: #1]}}
  \newcommand{\chen}[1]{\textcolor{yellow}{[chen: #1]}}
\else
  \newcommand{\chuan}[1]{}
  \newcommand{\li}[1]{}
  \newcommand{\xiao}[1]{}
  \newcommand{\peng}[1]{}
  \newcommand{\chen}[1]{}
\fi
\theoremstyle{plain}

\theoremstyle{definition}

\theoremstyle{remark}

\usepackage[textsize=tiny]{todonotes}

\icmltitlerunning{\method: \methodlong}

\makeatletter
\renewcommand{\Notice@String}{}
\makeatother
\begin{document}

\twocolumn[
  \icmltitle{Rethinking Diffusion for VI--ReID: From Pixels to Priors}



  \icmlsetsymbol{equal}{*}

  \begin{icmlauthorlist}
    \icmlauthor{Qing Li}{equal,yyy}
    \icmlauthor{Jiesheng Xiao}{equal,yyy}
    \icmlauthor{Junzhou Chen}{sch}
    \icmlauthor{Chuan Yan}{stanford}
    \icmlauthor{Xiaojiang Peng}{yyy}
  \end{icmlauthorlist}
  \icmlaffiliation{yyy}{School of Artificial Intelligence, Shenzhen Technology University, Shenzhen, 518118, Guangdong, P.R. China}
  \icmlaffiliation{sch}{School of Intelligent Systems Engineering, Shenzhen Campus of Sun Yat-sen University, Shenzhen, 518107, Guangdong, P.R. China}
  \icmlaffiliation{stanford}{Computer Science, Stanford University, Stanford, USA}
  \icmlcorrespondingauthor{Chuan Yan}{chuanyan@stanford.edu}
  \icmlcorrespondingauthor{Xiaojiang Peng}{pengxiaojiang@sztu.edu.cn}

  \icmlkeywords{Visible--Infrared ReID, Diffusion Priors, P2P--VI}

  \vskip 0.3in
]



\printAffiliationsAndNotice{\icmlEqualContribution
Author emails: Qing Li (\texttt{liqing@sztu.edu.cn});
Jiesheng Xiao (\texttt{2410263040@stumail.sztu.edu.cn});
Junzhou Chen (\texttt{chenjunzhou@mail.sysu.edu.cn}).}

\begin{abstract}
\chuan{every one's personal comment command is ready, leave your comment by \textbackslash your\_last\_name\{\}}
Visible--infrared person re-identification (VI--ReID) faces a persistent data‑hunger bottleneck: assembling identity‑consistent cross‑modal pairs at scale is prohibitively hard. 
We argue that importing diffusion priors—identity‑preserving, modality‑robust cues encoded by pretrained diffusion models—offers a viable route forward beyond ever‑tighter discriminative objectives. 
We operationalize this idea via two complementary channels aimed at efficient prior utilization. First, pose‑guided conditioning expands pose diversity while preserving identity across RGB/IR, providing controllable, identity‑consistent supervision where real pairs are scarce. 
Second, we align the ReID network to multi‑scale intermediate features of a pretrained diffusion model, transferring identity‑invariant and modality‑robust cues at the feature level. 
With the pixel-to-prior information from diffusion models, we find that more challenging pose queries can be distinguished, and there is a consistent increase in inter-ID dispersion and intra-ID compactness.
We refer to this two-channel framework as \methodlong\ (\method).
Experiments across standard protocols on SYSU‑MM01 and LLCM consistently show gains over the baseline DiVE on multiple backbones, with ablations confirming the complementary value of controllable synthesis and feature‑level transfer.
\end{abstract}
    
\section{Introduction}
\label{sec:intro}

Visible--infrared person re-identification (VI--ReID) aims to match identities across heterogeneous RGB/IR sensors. Progress has been steady, yet the field remains constrained less by model capacity than by data: assembling identity‑consistent cross‑modal pairs at scale is prohibitively difficult. Public benchmarks (e.g., SYSU‑MM01, LLCM, RegDB) are limited in scale and in their coverage of structured variation (pose, view, occlusion), leaving models chronically data‑hungry and prone to saturate under scarce supervision\cite{sysu,llcm,regdb}.

\begin{figure}[t]
    \centering
    \includegraphics[width=\columnwidth]{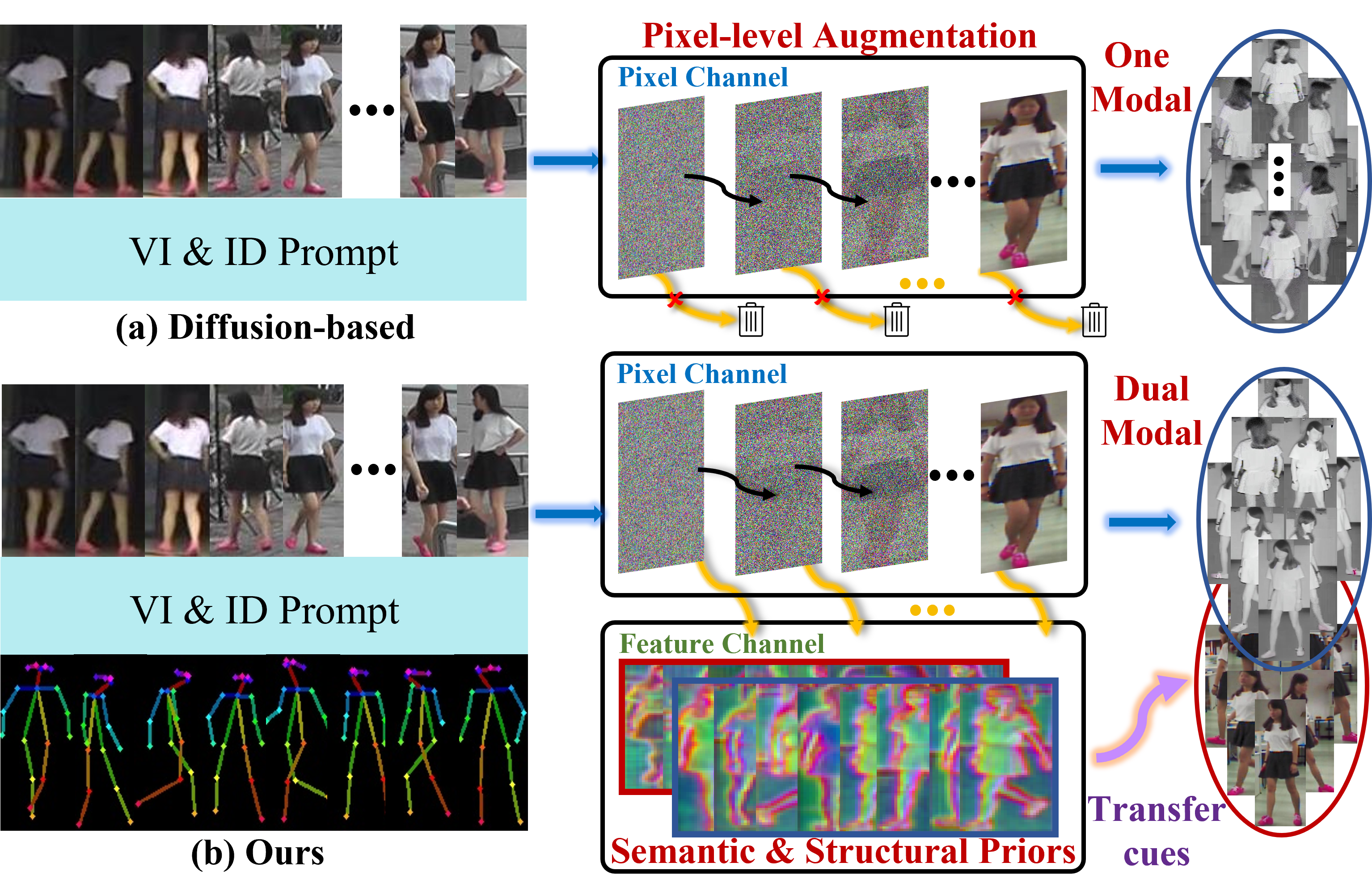}
    \caption{Motivation and overview. We treat pretrained diffusion models as a reservoir of transferable priors for VI--ReID and exploit them through two channels: a pose-guided \emph{pixel channel} for data augmentation and a \emph{feature channel} for prior transfer via feature-level alignment (beyond pixel-only augmentation such as DiVE~\cite{dive}).}
    \label{fig:mv}
\end{figure}

We argue that VI--ReID needs external priors rather than ever‑tighter discriminative objectives. Recent text‑to‑image diffusion models, pretrained on web‑scale corpora, encode identity‑preserving, modality‑robust cues—diffusion priors—that capture multi‑scale structure and semantics along the denoising trajectory\cite{diffusion}. Crucially, modern conditioning and personalization techniques (e.g., ControlNet, LoRA, textual inversion) make precise, identity‑consistent manipulation feasible for task‑specific control\cite{controlNet,lora,textual_inversion}. DiVE further demonstrates that learnable identity tokens can steer synthesis for VI--ReID, providing an existence proof that identity priors are actionable in practice\cite{dive}. Taken together, these developments make “prior injection” a realistic and timely route for VI--ReID. However, most methods on this route still treat the \emph{prior} merely as pixel-level, single modality data augmentation as Fig.~\ref{fig:mv} (a), thus failing to fully leverage the diffusion models' \emph{identity-invariant prior} learned from web-scale data.

We study how to operationalize this route with an emphasis on efficiency—moving from “more pixels” to “better priors” as Fig.~\ref{fig:mv} (b). 
Our methodology uses two complementary channels. 
On the pixel channel, we augment the real dataset with pose‑guided, identity‑consistent paired‑synthetic RGB--IR, avoiding intra‑pair real–synthetic mismatch.
On the feature channel, we perform feature‑level prior transfer (representation alignment) that aligns a compact ReID encoder to multi‑scale intermediate features of a pretrained diffusion model (the prior source), providing high‑density supervision beyond pixel space. The channels are designed to be complementary rather than mutually exclusive.

Therefore, we introduce \method, which uses a ReID‑aware conditioning strategy—an identity bank, a modality token, and a pose map—to reduce random sampling’s structural under‑coverage and identity drift in fine‑grained VI--ReID. This task‑specific conditioning yields paired‑synthetic RGB--IR supervision per identity that complements real data. Real and paired‑synthetic data are used jointly.

We instantiate this methodology with two concrete designs—pose‑controllable synthesis and feature‑level prior transfer (representation alignment)—and observe consistent gains over a strong synthesis‑only baseline, DiVE, under standard VI--ReID protocols\cite{dive}. For example, on SYSU‑MM01 (all‑search) with AGW we observe +14.5 Rank‑1 and +12.6 mAP; with DEEN we reach 86.29\%/88.28\% (Rank‑1/mAP) on indoor‑search; and on LLCM with CAJ (IR→VIS) we attain 69.18\% mAP, outperforming DiVE by +12.38 mAP. \li{original result is not correct.}\chuan{updated}These results are consistent with the view that importing diffusion priors is effective and data‑efficient. 

Our contributions are three‑fold:
\begin{itemize}

  \item We advocate and formalize an external \emph{diffusion‑prior} route for VI--ReID, defining priors as identity‑preserving, modality‑robust cues encoded by pretrained diffusion models.
  \item We present a complementary two‑channel methodology that emphasizes prior‑use efficiency rather than pixel quantity: pixel‑side pose‑guided paired‑synthetic supervision that complements real data and avoids intra‑pair real–synthetic mismatch, and feature‑side feature‑level prior transfer (representation alignment) to multi‑scale diffusion features.
  \item We provide initial evidence on SYSU‑MM01 and LLCM with gains over DiVE under standard protocols, and outline a roadmap for controlled comparisons and stress tests to further isolate prior‑transfer benefits.

\end{itemize}

\section{Related Work}
\label{sec:related}

\noindent\textbf{Discriminative VI--ReID.} Visible--infrared person re-identification (VI--ReID) targets identity matching across heterogeneous RGB/IR sensors. Mainstream methods learn modality-invariant yet identity-discriminative representations via semantic alignment and affinity reasoning\cite{saai}, cross-modality Transformers\cite{ir5}, higher-order structure modeling\cite{ir6}, and cross-modality knowledge transfer\cite{ir7}. Robust training has also been explored under noisy labels\cite{ir8}, with stronger backbones and benchmarks such as DEEN and LLCM\cite{ir12,llcm}, and survey‑level analyses\cite{agw}. Despite steady progress, performance is ultimately bounded by the scale and coverage of public datasets (pose/view/occlusion diversity)\cite{sysu,llcm,regdb}, leaving models data‑hungry under scarce or biased supervision.

\begin{figure*}[t]
    \centering
    \includegraphics[width=\textwidth]{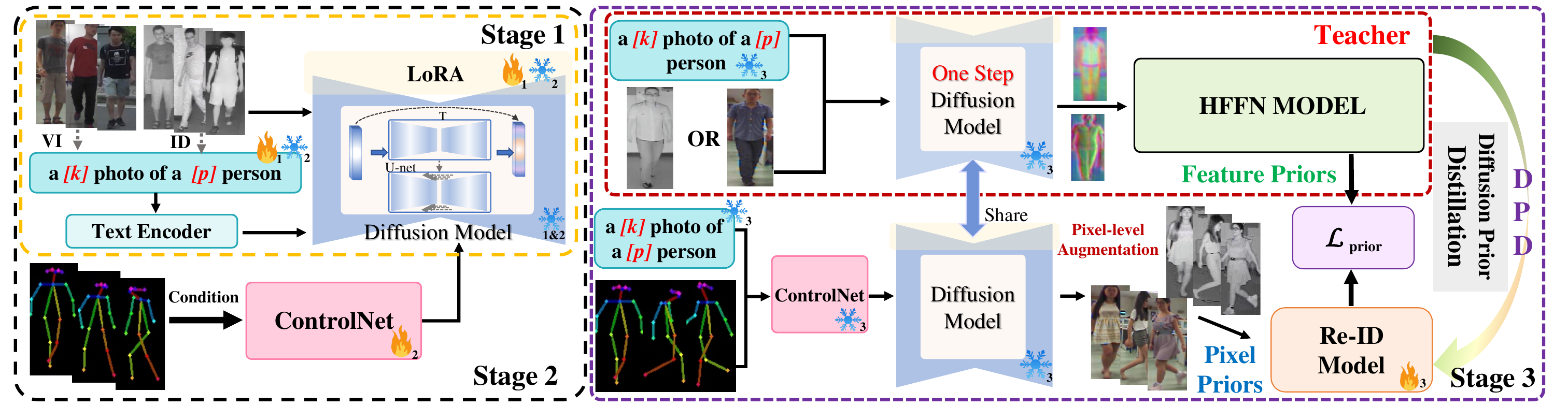}
    \caption{Overview of \method~: a three-stage pipeline. (1) We personalize the diffusion model with identity token $[p]$ and modality tokens $[k]$, (2) train pose-guided generation to synthesize identity-consistent images, and (3) train the ReID student with two diffusion priors: pose-guided paired synthesis for pixel-level augmentation and multi-level U-Net features from a single denoising step for feature-level prior transfer.}
    \label{fig:framework}
\end{figure*}

\noindent\textbf{Generative augmentation.} Generative augmentation expands cross‑modal training data. Early work aligned RGB--IR at the pixel/feature level\cite{align_gan}. Recent diffusion models enable higher‑fidelity unpaired translation and VI synthesis, as in VI‑Diff and DiVE\cite{ir4,dive}, and identity‑aware controllable diffusion for person generation\cite{pose28,pose29,intro_diff1}. These approaches primarily operate on the pixel route: they improve coverage by synthesizing more and richer images. However, most emphasize style translation, while lacking explicit, fine‑grained control over geometric attributes (e.g., pose) or relying on random sampling; this leaves structured variation under‑covered. Advances in conditioning, personalization, and local editing (e.g., ControlNet, LoRA, textual inversion, and prompt/region‑level editing) offer a broader trigger space beyond pose\cite{controlNet,lora,textual_inversion,hertz2023prompt,brooks2023instructpix2pix,mokady2023nulltext}. In particular, Null‑Text Inversion enables identity‑preserving edits of real images; related variants improve local redraw and faithful reconstructions (e.g., SDEdit and PnP‑Inversion)\cite{meng2021sdedit,ju2024pnpinversion},\xiao{No related articles about PnP-Inversion can be found on Google Scholar.}\chuan{I think it should be this one https://github.com/cure-lab/PnPInversion} complementing our task‑driven controllable synthesis (pose trigger) and our representation‑level prior transfer.

\noindent\textbf{Diffusion priors.} Beyond pixels, we import diffusion priors into compact ReID networks. On the pixel side, pose‑guided paired‑synthetic supervision can target identity‑consistent augmentation. On the representation side, feature‑level prior transfer aligns a ReID encoder to multi‑scale diffusion features without relying solely on pixel supervision. Prior works related to representation‑level transfer for person(-related) tasks\cite{dt4,dt5,dt6,dt14,dt10,dt11} and to leveraging diffusion priors in retrieval/search settings\cite{leveraging} point to the feasibility of feature‑level transfer, but do not cover the specific, complementary two‑channel methodology we study in VI--ReID. Our work positions controllable synthesis and diffusion‑prior transfer as two sides of the same agenda—efficient prior utilization—rather than competing alternatives, and provides initial evidence against a strong synthesis‑only baseline (DiVE) under standard protocols\cite{dive}.

\section{Methods}
\label{sec:methods}
As illustrated in Fig.~\ref{fig:framework}, we propose \method, a progressive three-stage framework that harnesses diffusion models for VI-ReID through \emph{pixel-level synthesis} and \emph{feature-level regularization}.
Stage~1 adapts a pretrained text-to-image diffusion model to capture dataset-specific identity characteristics.
Stage~2 introduces structural control to decouple identity from pose, enabling precise pose-guided generation.
Stage~3 integrates these components into a dual-channel ReID training strategy: the pixel channel uses the frozen pose-guided generator to synthesize pose-aligned RGB--IR pairs for data expansion, while the feature channel extracts multi-level U-Net features from a single denoising step as diffusion priors to regularize the ReID encoder via feature alignment.

\subsection{Preliminaries}
\label{sec:Preliminaries}
We represent identity with a learnable token $[p]$ stored in an identity bank (one token per person), optimized during personalization via back-propagation whenever that identity appears in the prompt.
Modality is specified by fixed tokens $[k]\in\{\text{RGB}, \text{IR}\}$ (not learned), and pose maps provide explicit structural guidance for pose control.
Together, $( [p], [k], C_{\text{pose}} )$ enables identity-preserving, modality-aware synthesis in the pixel channel, and supports extracting identity-conditioned diffusion feature priors for representation alignment in the feature channel.

\subsection{Pixel Channel: ReID-Aware Conditioning and Paired Synthesis}
\label{sec:control_generate}
\textbf{Formulation.}
Given a training image $x$, we encode it to the latent $z_0$ and sample a timestep $t$ and noise $\epsilon\sim\mathcal{N}(0,I)$ to obtain $z_t=\sqrt{\alpha_t}z_0+\sqrt{1-\alpha_t}\epsilon$.
Our pose-guided generator predicts the noise conditioned on the identity token $[p]$, modality token $[k]\in\{\text{RGB},\text{IR}\}$, and pose map $C_{\text{pose}}$:
\begin{equation}
\hat{\epsilon}=\epsilon_{\theta}\!\left(z_t,\, t \mid [p],[k], C_{\text{pose}}\right).
\end{equation}
We train the pose-conditioned control branch (with the diffusion backbone frozen) using the standard denoising objective:
\begin{equation}
\mathcal{L}_{\text{pose}}=\mathbb{E}\big[\|\epsilon-\hat{\epsilon}\|_2^2\big].
\end{equation}
At synthesis time, for the same identity $[p]$ and pose $C_{\text{pose}}$, switching $[k]$ produces a paired RGB--IR sample at the specified pose.

\textbf{ReID-Aware Conditioning Strategy (Identity--Modality--Pose).}
Existing pose-controllable generation models (e.g., ControlNet) are primarily designed for generic image synthesis scenarios, focusing on visual quality and appearance realism.
However, person re-identification (ReID) images are often characterized by low resolution, occlusion, illumination variations, and cross-modality discrepancies, which makes it challenging to preserve identity-related structure under random sampling.
Rather than proposing a new architecture, we adopt a ReID-aware conditioning strategy (identity token $[p]$, modality token $[k]$, and pose map) to generate paired-synthetic RGB--IR samples per identity, providing controllable, identity-consistent supervision that complements real data and avoids intra-pair real--synthetic mismatch.

Concretely, we freeze a large-scale pre-trained diffusion model (Stable Diffusion) as the backbone to provide stable and transferable generative priors, and introduce trainable conditioning branches to incorporate pose-conditioned structural constraints.
Crucially, conditioning uses both explicit pose maps and the learned identity token $[p]$: pose maps deliver fine-grained structural control, while $[p]$ steers the generator to the same person across poses, yielding identity-consistent, pose-diverse samples essential for ReID-oriented augmentation.

We train the ControlNet-based pose guidance under our ReID-aware conditioning on a pose-aware dataset $D_{\text{pose}}$, constructed from multiple public datasets, including Market1501~\cite{market1501}, SYSU~\cite{sysu}, MSMT17~\cite{MSMT17}, and DeepFashion~\cite{deepfashion}. For datasets used in downstream evaluation (e.g., SYSU-MM01, LLCM), we construct $D_{\text{pose}}$ using training split only and do not use any test identities or test images.
The dataset contains samples with clear poses and consistent identities. 
Each training instance consists of an input image, its corresponding pose map extracted by OpenPose~\cite{openpose}, and an associated text prompt. With the diffusion backbone kept frozen, we train pose-conditioned control modules.

\textbf{Dataset Expansion.}
Building on the retrained conditioning pipeline, we expand the training sets of SYSU-MM01 and LLCM with paired, pose-diverse RGB--IR synthesis. For each training identity $[p]$, we follow Pose2ID~\cite{pose2id} to enumerate eight representative poses and, for each pose, generate both modalities using the prompt ``a $[k]$ photo of a $[p]$ person'', where $[k]\in\{\text{RGB},\text{IR}\}$ is fixed. 
We choosed 1011 learned identities from Market1501~\cite{market1501} as our identity expansion bank. 
Therefore, for SYSU-MM01, we generate 8 images for each identity under each camera, covering 4 RGB and 2 IR cameras which results $6 \times 8 \times 1011 = 48{,}528$ synthetic images. Similarly, for the LLCM dataset, which is divided into 3 RGB cameras and 3 IR cameras, we generate 8 images per identity per camera, yielding a total of $6 \times 8 \times 1011 = 48{,}528$ synthetic images.\li{Update sets}\chuan{Urgent, the identity number of SYSU-MM01 didn't match to the experiment section says (395), need double check}\chuan{fixed} The generated images are merged with real training data; no synthetic images are used for evaluation.
\subsection{Feature Channel: Feature-Level Prior Distillation}
\label{sec:DPD}

Although our pixel channel enables pose-guided, identity-consistent RGB--IR synthesis, it still provides an \emph{indirect} supervision to representation learning: identity cues in rendered images may remain entangled with nuisance factors such as background, illumination, and texture, and the ReID encoder must further disentangle them from pixels. 
To complement data-level augmentation, we introduce a \emph{feature channel} that transfers diffusion priors \emph{directly} into the ReID feature space with negligible additional cost. 
Our key intuition is that, at a fixed diffusion timestep, a single forward pass of the personalized diffusion U-Net yields an identity-conditioned denoising correction (denoising representation), which is explicitly driven by the prompt ``a $[k]$ photo of a $[p]$ person''. 
Such one-step denoising representations provide an efficient teacher signal that complements pixel-level synthesis for learning modality-robust and identity-consistent features.
Importantly, this feature-level prior transfer is used only during training; inference runs a standalone ReID model.

\begin{figure}[t]
    \centering
    \includegraphics[width=0.7\columnwidth]{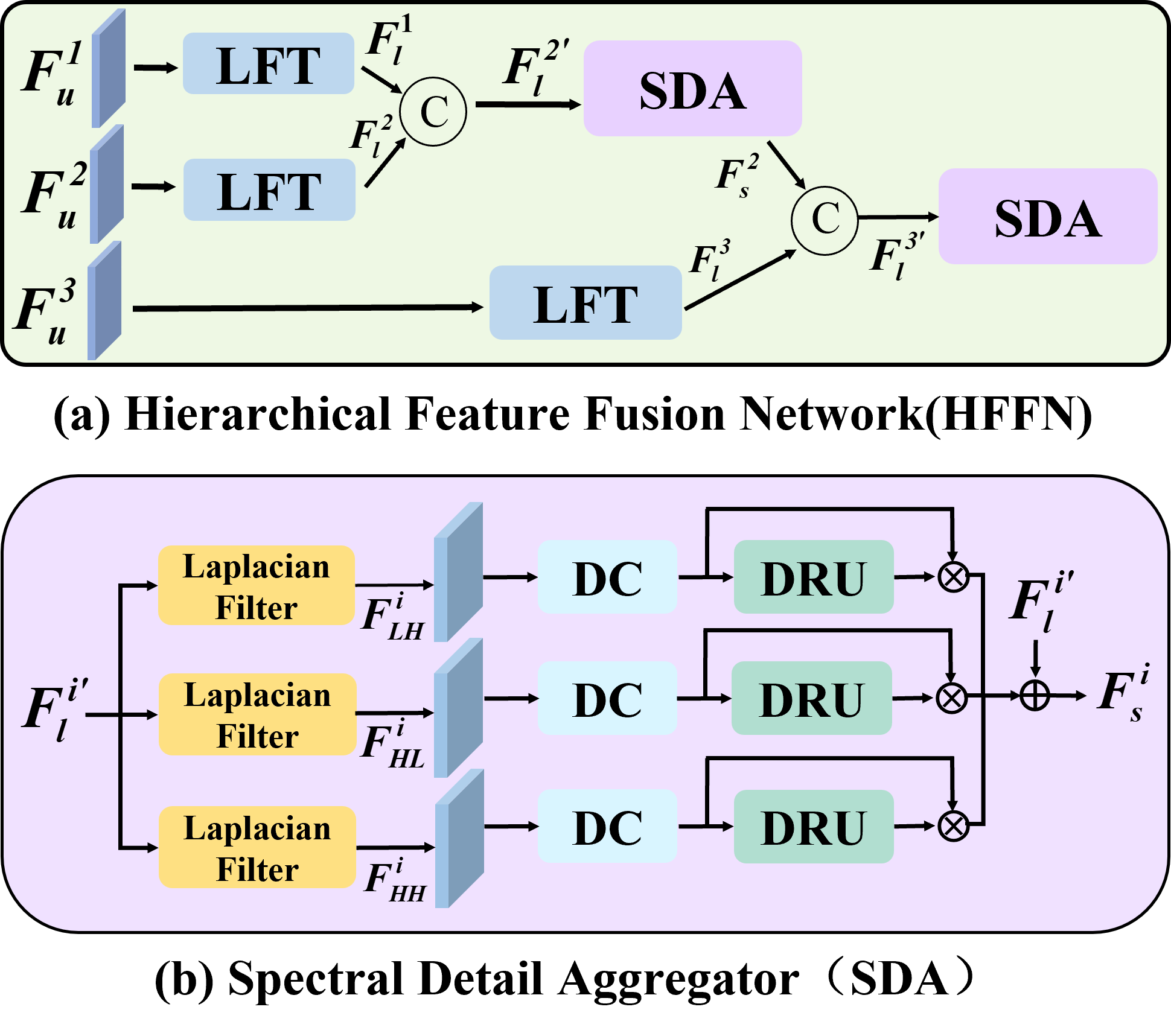}
    \caption{
    Overview of the HFFN with the embedded SDA. Multi-level diffusion features are progressively fused in HFFN, while SDA enhances high-frequency details via spectral decomposition and dynamic refinement; this prior adapter is used in the \method{} feature channel.
    }
    \label{fig:HFFN}
\end{figure}

\textbf{Distilling feature-level prior to ReID}
Given an input image $x$ with identity token $[p]$ and modality token $[k]$, we encode $x$ into a latent $z_0$ and obtain a noisy latent $z_t$ at a fixed timestep $t$ (no reverse sampling).
We feed $(z_t, t)$ into the personalized diffusion U-Net conditioned on the prompt ``a $[k]$ photo of a $[p]$ person'', and extract multi-level features from the upsampling stages.
Specifically, we collect $\{F^{l}_{u}(x,[p],[k])\}_{l=1}^{3}$ from Level~1--3, which provide a multi-scale diffusion prior for subsequent transfer.
As an optional stabilization, we can average priors within each identity; unless stated otherwise, we use per-image priors.
\begin{equation}
\bar{F}^{l}_{u}([p],[k])=\frac{1}{M}\sum_{j=1}^{M}F^{l}_{u}(x_j,[p],[k]),
\end{equation}
where $\{x_j\}_{j=1}^{M}$ are training images of identity $[p]$ under modality $[k]$. 
In practice, we compute diffusion priors per image for training; the identity-level averaging is an optional stabilization strategy for the teacher signal.
In feature channel, we extract priors from the personalized diffusion backbone (SD U-Net + LoRA + identity tokens); ControlNet is used only for pose-guided synthesis in the pixel channel.
For simplicity, we omit $t$ in $F^{l}_{u}(\cdot)$ since we fix $t{=}300$ throughout as a trade-off between semantic coherence and detail.

\textbf{Hierarchical Feature Fusion (HFFN) with Spectral Detail Aggregator (SDA).}
The raw U-Net features $\{F^{l}_{u}\}_{l=1}^{3}$ are multi-scale but not directly optimal for ReID supervision: they may still encode modality-specific appearance factors and, as observed in prior studies (e.g., DiffPS~\cite{leveraging}), diffusion denoising tends to emphasize low-frequency global structure.
We therefore introduce a lightweight \emph{prior adapter}, namely HFFN with an embedded SDA, to transform multi-level diffusion features into an identity-centric and modality-suppressed prior representation.
HFFN fuses coarse-to-fine features to emphasize shared structure across modalities, while SDA selectively enhances discriminative high-frequency details that are more identity-related than modality-specific appearance.
As shown in Fig.~\ref{fig:HFFN}, HFFN hierarchically fuses $\{F^{l}_{u}\}_{l=1}^{3}$ from coarse to fine, while SDA enhances discriminative details by spectral decomposition and adaptive high-frequency refinement.
The fused output is projected to obtain the final prior feature $F_{\text{prior}}$, which is then used to regularize the student ReID encoder via the prior-alignment loss in Sec.~\ref{sec:optimization}.

\subsection{Optimization}
\label{sec:optimization}

Our training objective integrates the two channels in a unified manner: the \emph{pixel channel} expands the supervised training set via paired synthesis, while the \emph{feature channel} regularizes the student representation by aligning it with diffusion-derived priors.

\textbf{Pixel channel supervision (ReID training on expanded data).}
Let $D_{\text{real}}$ denote the original VI--ReID training set and $D_{\text{syn}}$ denote the paired synthetic RGB--IR samples generated by the pixel channel (Sec.~\ref{sec:control_generate}).
We train the ReID student on the union $D_{\text{train}} = D_{\text{real}} \cup D_{\text{syn}}$ \emph{without changing the backbone-specific training recipe}.
Concretely, for any chosen VI--ReID baseline method/backbone, we keep its original optimization objective $\mathcal{L}_{\text{base}}$ (e.g., a combination of identity classification, metric learning, and method-specific auxiliary terms), and our framework introduces additional supervision on top of it:
\begin{equation}
\mathcal{L}_{\text{base}} \;=\; \mathcal{L}_{\text{cls}} + \mathcal{L}_{\text{tri}} + \mathcal{L}_{\text{aux}},
\end{equation}
where $\mathcal{L}_{\text{aux}}$ denotes auxiliary losses defined by the specific VI--ReID baseline.
Our pixel channel contributes training samples in $D_{\text{syn}}$ and thus enlarges the training set used to optimize $\mathcal{L}_{\text{base}}$.
The final objective further incorporates our feature-channel prior transfer loss, which is summarized together with the pixel channel in Sec.~\ref{sec:optimization}.

\textbf{Feature channel supervision (prior alignment).}
For each training sample in a mini-batch, we extract diffusion multi-level features with a single denoising step at the fixed timestep and obtain the adapted prior feature $F_{\text{prior}}$ through the prior adapter (HFFN+SDA; Sec.~\ref{sec:DPD}). We align the student feature $F_{\text{student}}$ with the prior feature using an MSE-based prior loss:
\begin{equation}
\mathcal{L}_{\text{prior}} =
\frac{1}{N}
\sum_{i=1}^{N}
\big\|
F^{i}_{\text{prior}} -
F^{i}_{\text{student}}
\big\|_{2}^{2},
\end{equation}
where $N$ is the batch size.
We apply the prior loss on the backbone embedding after a lightweight projection head (dimension-matched to $F_{\text{prior}}$) and stop gradients to the diffusion teacher.

\textbf{Overall objective.}
The final optimization objective is:
\begin{equation}
\label{eq:total_loss}
\mathcal{L}_{\text{total}} =
\mathcal{L}_{\text{base}} +
\lambda \mathcal{L}_{\text{prior}},
\end{equation}
where $\lambda$ balances the contribution of the feature-level prior transfer. Diffusion is used only during training; inference runs a standalone ReID model.

\section{Experiments}
\label{sec:expr}
\subsection{Experimental Setup}
\label{sec:exp_setup}
We evaluate on two VI--ReID benchmarks, SYSU-MM01 and LLCM, following their standard splits and protocols.
SYSU-MM01 is a widely used large-scale dataset, captured using four visible cameras and two near-infrared cameras. We use all 296 individuals from its original training set, and it is evaluated under two settings: all-search and indoor-search.
LLCM is a low-light cross-modality benchmark with a 2:1 train/test split; we report results for both VIS$\rightarrow$IR and IR$\rightarrow$VIS retrieval.
We use Rank-1 accuracy and mAP, averaged over 10 independent trials.\li{check is correct}\xiao{checked}

Our generative component is built on Stable Diffusion~1.5 with DiVE-style personalization (Textual Inversion for identity tokens and LoRA for camera/modality adaptation, rank 128), and uses ReID-ControlNet for pose-guided synthesis.

We set the prior-alignment weight $\lambda$ to 2 for AGW, 0.5 for CAJ and DART; for DEEN, we use $\lambda=1$ on SYSU-MM01 and $\lambda=0.1$ on LLCM.

\label{sec:main_results}
\renewcommand{\arraystretch}{1.1}
\begin{table*}[t]
\caption{Comparison with state-of-the-art methods on the SYSU-MM01 and LLCM datasets.
“+DiVE” and “+ \method(Ours)” denote results of baseline models equipped with DiVE and the proposed framework, respectively.}
\label{tab:ours_vs_dive}
\centering
\footnotesize
\begin{tabular}{ccccccccc}
\toprule
& \multicolumn{4}{c}{SYSU-MM01} & \multicolumn{4}{c}{LLCM} \\
\cmidrule(lr){2-5} \cmidrule(lr){6-9}
Methods & \multicolumn{2}{c}{All search} & \multicolumn{2}{c}{Indoor search} &
\multicolumn{2}{c}{VIS to IR} & \multicolumn{2}{c}{IR to VIS} \\
\cmidrule(lr){2-3} \cmidrule(lr){4-5} \cmidrule(lr){6-7} \cmidrule(lr){8-9}
& R-1 & mAP & R-1 & mAP & R-1 & mAP & R-1 & mAP \\
\midrule
AGW \cite{agw} & 47.50 & 47.65 & 54.17 & 62.97 & 49.13 & 55.80 & 63.72 & 47.21 \\
+ DiVE\cite{dive} & 57.47 & 56.18 & 63.72 & 70.54 & 51.60 & 58.53 & 63.54 & 50.21 \\
 \cellcolor{gray!15}+ \method(Ours)
& \cellcolor{gray!15}71.97 & \cellcolor{gray!15}68.74
& \cellcolor{gray!15}76.72 & \cellcolor{gray!15}81.25
& \cellcolor{gray!15}53.86 & \cellcolor{gray!15}60.60
& \cellcolor{gray!15}65.93 & \cellcolor{gray!15}52.42 \\
\midrule
CAJ \cite{caj} & 69.88 & 66.89 & 76.26 & 80.37 & 49.86 & 56.40 & 63.73 & 47.71 \\
+ DiVE\cite{dive} & 73.27 & 69.82 & 78.39 & 82.13 & 52.92 & 59.40 & 64.73 & 56.80 \\
 \cellcolor{gray!15}+ \method(Ours)
& \cellcolor{gray!15}78.88 & \cellcolor{gray!15}74.68
& \cellcolor{gray!15}82.77 & \cellcolor{gray!15}85.44
& \cellcolor{gray!15}57.85 & \cellcolor{gray!15}64.19
& \cellcolor{gray!15}67.37 & \cellcolor{gray!15}69.18 \\
\midrule
DART \cite{ir8} & 68.72 & 66.29 & 72.52 & 78.17 & 52.97 & 59.28 & 65.33 & 51.13 \\
+ DiVE\cite{dive} & 72.06 & 68.83 & 76.38 & 81.12 & 54.89 & 61.24 & 65.47 & \cellcolor{gray!15}59.59 \\
 \cellcolor{gray!15}+ \method(Ours)
& \cellcolor{gray!15}78.77 & \cellcolor{gray!15}74.97
& \cellcolor{gray!15}83.56 & \cellcolor{gray!15}86.26
& \cellcolor{gray!15}57.68 & \cellcolor{gray!15}63.92
& \cellcolor{gray!15}69.87 & 56.46 \\
\midrule
DEEN \cite{ir12} & 74.70 & 71.80 & 80.30 & 83.30 & 55.52 & 62.07 & 69.21 & 55.52 \\
+ DiVE\cite{dive} & 79.07 & 74.96 & 82.98 & 85.90 & 59.30 & 65.90 & 72.99 & 59.43 \\
 \cellcolor{gray!15}+ \method(Ours)
& \cellcolor{gray!15}80.48 & \cellcolor{gray!15}77.06
& \cellcolor{gray!15}86.29 & \cellcolor{gray!15}88.28
& \cellcolor{gray!15}60.66 & \cellcolor{gray!15}67.11
& \cellcolor{gray!15}74.57 & \cellcolor{gray!15}60.75 \\
\bottomrule
\end{tabular}
\end{table*}

\subsection{Main Results}
Table~\ref{tab:ours_vs_dive} reports results on SYSU-MM01 and LLCM by plugging our framework into four representative VI--ReID backbones (AGW, CAJ, DART, DEEN) and comparing against the DiVE-based augmentation.
Across all backbones, datasets, and evaluation settings, \textbf{+ \method(Ours) consistently improves over +DiVE}, demonstrating strong compatibility with diverse ReID architectures.

\renewcommand{\arraystretch}{1.15}
\begin{table}[t]
\caption{Two-channel ablation on SYSU-MM01 using DEEN. ``Pixel'' denotes enabling the Pixel Channel (pose-guided synthesis), and ``Feature'' denotes enabling the Feature Channel (prior transfer).}
\label{tab:rcn_hffn_sysu_llcm}
\centering
\small
\begin{tabular}{cc|cc|cc}
\toprule
\multicolumn{2}{c|}{\textbf{Channels}} &
\multicolumn{2}{c|}{\textbf{All search}} &
\multicolumn{2}{c}{\textbf{Indoor search}} \\
\cmidrule(lr){1-2} \cmidrule(lr){3-4} \cmidrule(lr){5-6}
\textbf{Pixel} & \textbf{Feature} & \textbf{R-1} & \textbf{mAP} & \textbf{R-1} & \textbf{mAP} \\
\midrule
\xmark & \xmark & 74.70 & 71.80 & 80.30 & 83.30 \\
\cmark & \xmark & 78.11 & 74.87 & 84.17 & 86.52 \\
\xmark & \cmark & 75.40 & 72.45 & 82.75 & 85.22 \\
\cellcolor{gray!15}\cmark & \cellcolor{gray!15}\cmark &
\cellcolor{gray!15}80.48 & \cellcolor{gray!15}77.06 &
\cellcolor{gray!15}86.29 & \cellcolor{gray!15}88.28 \\
\bottomrule
\end{tabular}
\end{table}

On SYSU-MM01 (all-search), the gains are particularly large for AGW, improving Rank-1/mAP from 57.47/56.18 to 71.97/68.74 (+14.50/+12.56).
Notably, our method also brings consistent improvements for stronger backbones: for DEEN under indoor-search, we achieve 86.29 Rank-1 and 88.28 mAP, outperforming +DiVE (82.98/85.90).
On LLCM, we observe clear gains on the more challenging IR$\rightarrow$VIS direction; for CAJ, mAP improves from 56.80 to 69.18 (+12.38).

These results indicate that our approach improves both cross-modality alignment and retrieval robustness, and we further isolate the contributions of pose control and feature-level prior transfer in Sec.~\ref{sec:ablation_analysis}.

\subsection{Ablation Studies and Analyses}
\label{sec:ablation_analysis}
\textbf{Two-channel decomposition.}
We first isolate the contributions of our two channels: the \emph{Pixel Channel} (pose-guided paired synthesis) and the \emph{Feature Channel} (feature-level prior transfer).
Table~\ref{tab:rcn_hffn_sysu_llcm} shows that each channel individually improves the baseline, and combining both yields the best performance, indicating complementary benefits in data-level augmentation and representation-level regularization.

\begin{table}[t]
\centering
\caption{Pixel Channel effectiveness on SYSU-MM01 (all-search) under a matched augmentation protocol (augmenting \emph{only} the IR modality): DiVE generates 18 IR samples per identity with randomly sampled poses, while our Pixel Channel generates 8 pose-guided IR samples per identity. Despite using fewer synthetic images, our Pixel Channel consistently yields better downstream ReID performance across backbones, supporting a ``fewer-but-better'' data quality advantage.}
\label{tab:DiVE_RCN}
\resizebox{\linewidth}{!}{
\begin{tabular}{ccccccccc}
\toprule
\multirow{2}{*}{\textbf{Method}} &
\multicolumn{2}{c}{\textbf{AGW}} &
\multicolumn{2}{c}{\textbf{CAJ}} &
\multicolumn{2}{c}{\textbf{DART}} &
\multicolumn{2}{c}{\textbf{DEEN}} \\
\cmidrule(lr){2-3} \cmidrule(lr){4-5} \cmidrule(lr){6-7} \cmidrule(lr){8-9}
& R-1 & mAP & R-1 & mAP & R-1 & mAP & R-1 & mAP \\
\midrule
+DiVE (18 random poses)
& 63.72 & 70.54
& 78.39 & 82.13
& 76.38 & 81.12
& 82.98 & 85.90 \\
\cellcolor{gray!15}+ Ours(Pixel) (8 pose-guided)
& \cellcolor{gray!15}73.37 & \cellcolor{gray!15}78.21
& \cellcolor{gray!15}79.40 & \cellcolor{gray!15}82.86
& \cellcolor{gray!15}79.84 & \cellcolor{gray!15}83.16
& \cellcolor{gray!15}83.76 & \cellcolor{gray!15}86.11 \\
\bottomrule
\end{tabular}
}
\end{table}

\begin{figure*}[htbp]
    \centering
    \includegraphics[width=\textwidth]{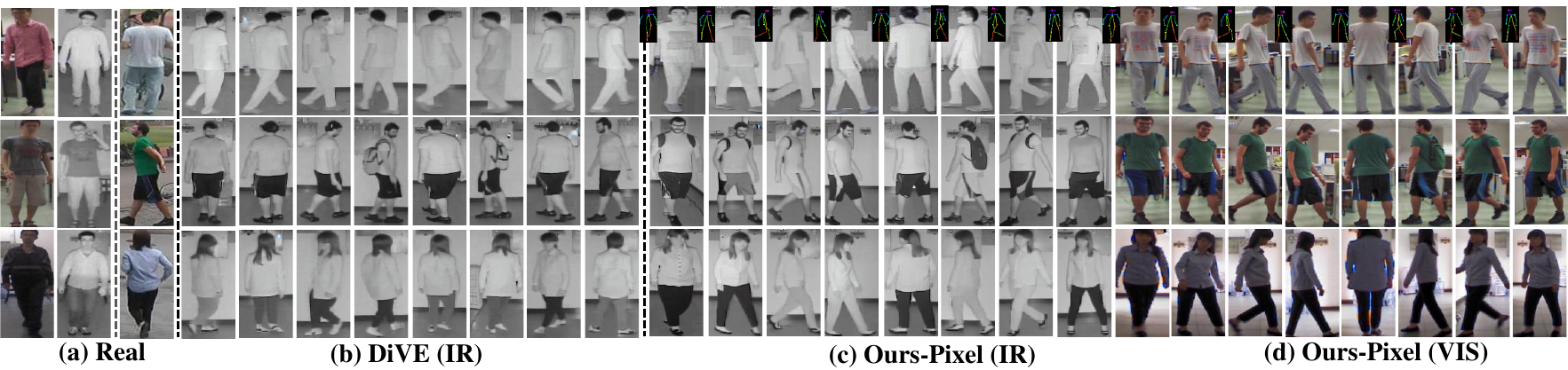}
    \caption{Qualitative comparison of synthetic IR augmentation under a matched protocol (augmenting only the IR modality). (a) Real VIS/IR samples from SYSU-MM01 with a real identity reference from Market-1501. (b) DiVE produces IR images with randomly sampled poses, often leading to redundant or inconsistent pose coverage and less stable modality appearance. (c) Our Pixel Channel generates a compact, pose-guided IR sequence with structured pose coverage. (d) The corresponding synthesized VIS sample from our paired generation. Overall, pose guidance yields more systematic pose diversity and more consistent cross-modality supervision.}
    \label{fig:dive_vs_pixel_vis}
\end{figure*}

\begin{figure}[htbp]
    \centering
    \includegraphics[width=1\columnwidth]{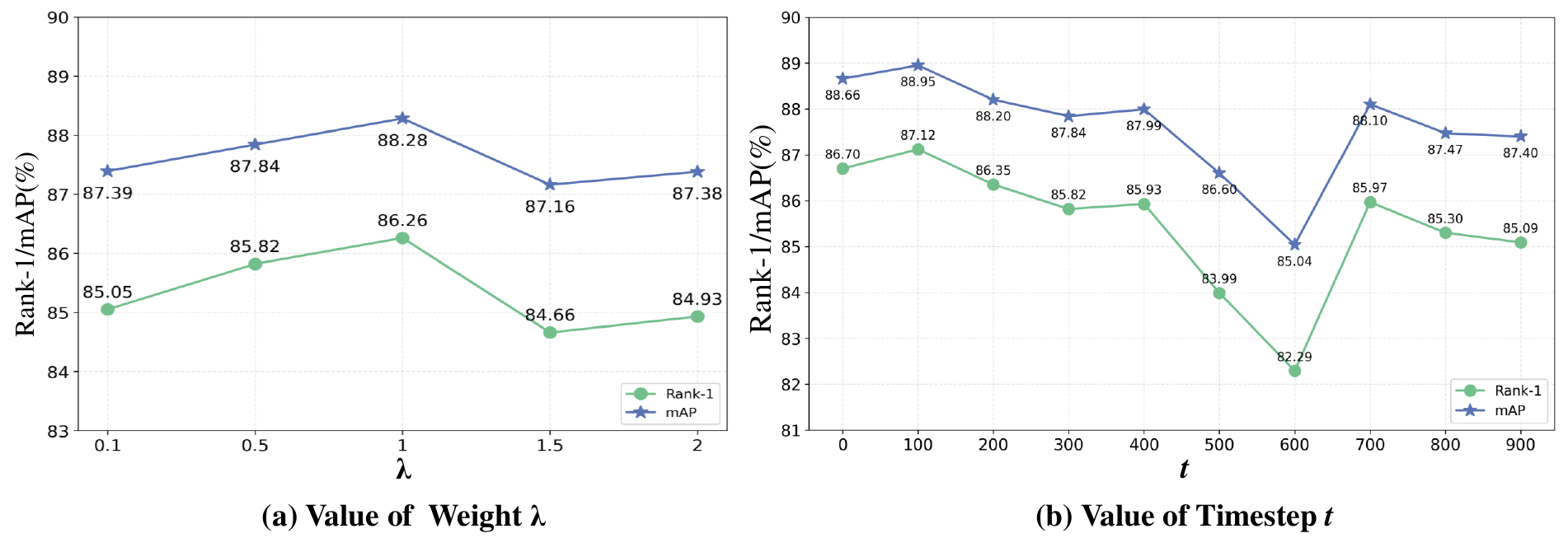}
    \caption{VI--ReID performance regarding to different feature channel weight $\lambda$ in equation~\ref{eq:total_loss} and different diffusion timestep $t$, respectively.\xiao{need to be done}\chuan{caption updated}}
    \label{fig:lambda_t_sweeping}
\end{figure}

\textbf{Pixel Channel effectiveness: fewer but better synthetic IR augmentation.}
We evaluate the Pixel Channel by directly comparing against the DiVE-based augmentation under a matched training protocol: both methods augment \emph{only the IR modality} while keeping the same ReID backbone and training recipe.
The only difference lies in how the synthetic IR images are produced: DiVE generates 18 IR images per identity with randomly sampled poses, whereas our Pixel Channel generates 8 IR images per identity under a fixed set of representative poses.
As shown in Table~\ref{tab:DiVE_RCN}, our pose-guided synthesis consistently yields better downstream ReID performance across multiple backbones despite using fewer synthetic samples (e.g., AGW improves from 63.72/70.54 to 73.37/78.21 in Rank-1/mAP).
This ``fewer-but-better'' result suggests that \emph{controlled and structured pose coverage} produces higher-quality cross-modality supervision than simply increasing the number of randomly posed samples, leading to more effective IR augmentation for VI--ReID.

Fig.~\ref{fig:dive_vs_pixel_vis} provides a qualitative comparison under the same ``IR-only augmentation'' setting.
Given: (a) the same identity reference, real SYSU-MM01 samples and a real Market-1501 image and for context,
(b) DiVE synthesizes IR images with randomly sampled poses, which often results in redundant or inconsistent pose coverage and less stable modality appearance.
(c) In contrast, our Pixel Channel uses explicit pose guidance to generate a compact yet structured IR sequence paired with (d) its corresponding VIS sample,
yielding more systematic pose coverage and more consistent IR characteristics.
This visual evidence complements Table~\ref{tab:DiVE_RCN} and helps explain why pose-guided synthesis achieves better ReID gains even with fewer synthetic images.

\renewcommand{\arraystretch}{1.15}
\begin{table}[t]
\caption{Effect of incorporating different visible-modality ReID datasets for our framework.}
\label{tab:visible_dataset}
\resizebox{\linewidth}{!}{
\centering
\small
\begin{tabular}{lcccc}
\toprule
\textbf{Dataset selection} & \multicolumn{2}{c}{\textbf{SYSU}} & \multicolumn{2}{c}{\textbf{LLCM}} \\
\cmidrule(lr){2-3} \cmidrule(lr){4-5}
 & \textbf{R-1} & \textbf{mAP} & \textbf{R-1} & \textbf{mAP} \\
\midrule
Baseline & 74.70 & 71.80 & 55.52 & 62.07 \\
\cellcolor{gray!15}+ Ours(Market1501) & \cellcolor{gray!15}78.11 & \cellcolor{gray!15}74.87 & \cellcolor{gray!15}60.66 & \cellcolor{gray!15}67.11 \\
\cellcolor{gray!15}+ Ours(Market1501\&CUHK-NP) & \cellcolor{gray!15}80.41 & \cellcolor{gray!15}76.58 & \cellcolor{gray!15}61.32 & \cellcolor{gray!15}67.74 \\
\bottomrule
\end{tabular}
}
\end{table}

\textbf{Feature Channel analyses.}
We analyze the sensitivity of the Feature Channel to key hyper-parameters, including the prior-alignment weight $\lambda$ and the diffusion timestep used for prior extraction.

As shown in Fig.~\ref{fig:lambda_t_sweeping} (a), performance varies smoothly with $\lambda$ and peaks at a moderate value, suggesting that overly strong prior alignment can overly constrain representation learning. As shown in Fig.~\ref{fig:lambda_t_sweeping} (b), intermediate timesteps $t$ provide a favorable trade-off between semantic coherence and discriminative details for prior transfer, which is consistent with our default choice.\xiao{I have combined Image 4 and Image 5. Here, some modifications are needed.}\chuan{done}

\textbf{Scalability to external visible data.}
Finally, we study whether our framework can leverage additional visible-modality ReID datasets.
Table~\ref{tab:visible_dataset} shows that incorporating additional visible-modality ReID datasets (e.g., Market1501 and CUHK-NP) for personalization consistently improves performance on both SYSU-MM01 and LLCM, supporting the scalability of our approach.

\subsection{Visualizations}
\label{sec:visualizations}

\begin{figure}[htbp]
    \centering
    \includegraphics[width=\columnwidth]{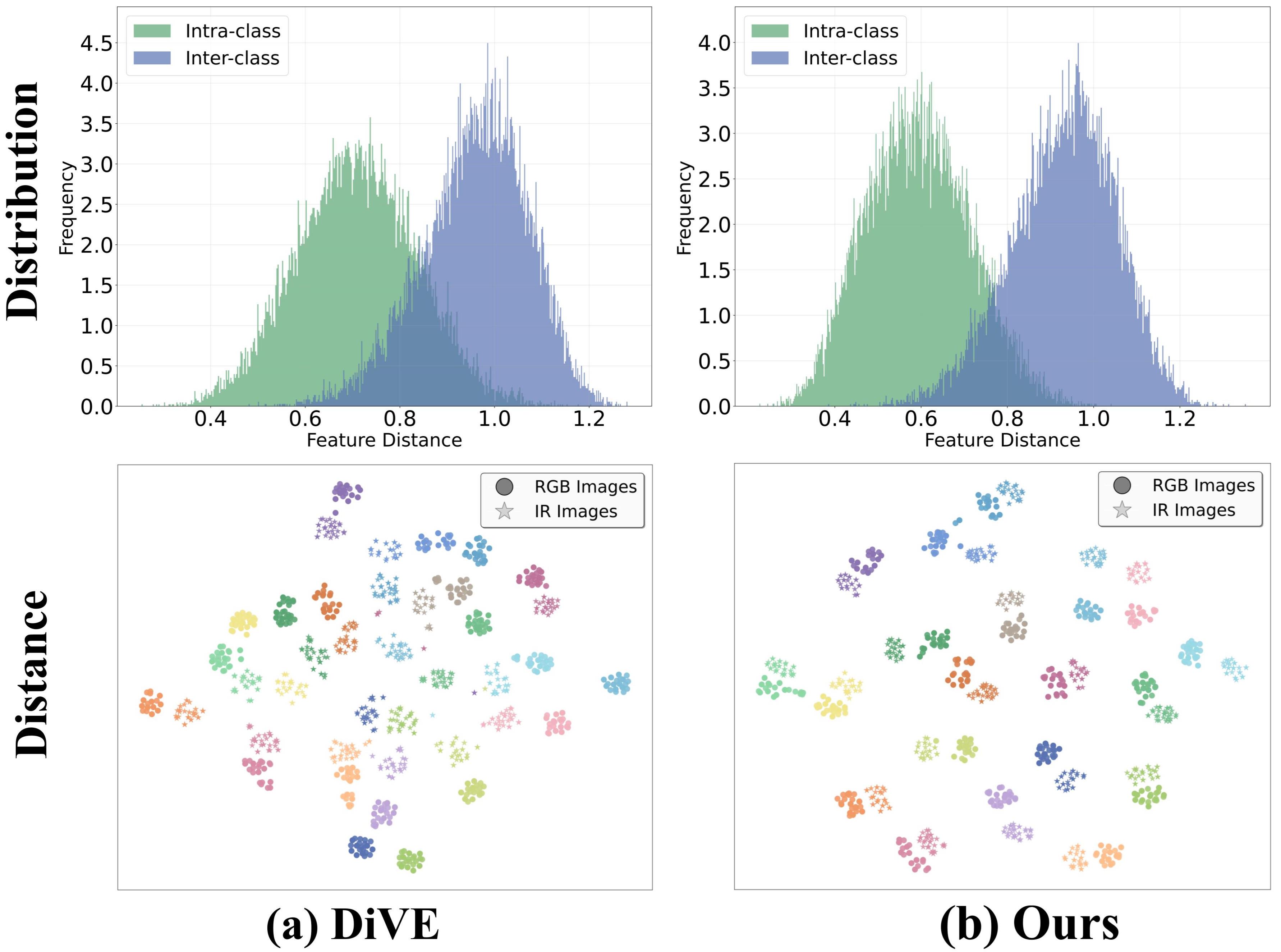}
    \caption{Feature-space comparison on synthetic RGB--IR pairs generated by +DiVE and + \method(Ours). Row 1: shows the intra-class and inter-class distribution; Row 2: shows t-SNE visualization. + \method(Ours) reduces intra-class distances, increases inter-class margins, and yields more compact and better separated t-SNE clusters, indicating more discriminative cross-modality embeddings.}
    \label{fig:tsne}
\end{figure}

\textbf{Feature Channel design: necessity of HFFN filtering.}
To verify that the Feature Channel gains are not solely from diffusion features themselves, we ablate the prior adapter by removing HFFN and directly aligning the student feature with \emph{raw} diffusion U-Net features using the same prior loss.
Table~\ref{tab:hffn_ablation} shows that HFFN consistently improves performance over the ``w/o HFFN'' variant, supporting its role in filtering modality-related factors and producing more identity-centric priors for alignment.

\renewcommand{\arraystretch}{1.15}
\begin{table}[t]
\caption{Ablation result of HFFN module tested with the SYSU-MM01 dataset and CAJ baseline. ``w/o HFFN'' means using simple MLP module for the feature adaption from diffusion feature to the ReID feature, while ``w HFFN'' means using our proposed feature adaption module.\xiao{The textual description will be provided later.}\chuan{Need explain what method CAJ exatctly represented, we need to make this caption self-contained}\xiao{Both use our pixel method and distillation method. The difference is that we use the HFFN module, while not using HFFN means using a simple MLP for multimodal fusion.}\chuan{caption updated}}
\label{tab:hffn_ablation}
\centering
\small
\begin{tabular}{c|cc|cc}
\toprule
\textbf{Method} &
\multicolumn{2}{c|}{\textbf{All search}} &
\multicolumn{2}{c}{\textbf{Indoor search}} \\
\cmidrule(lr){2-3} \cmidrule(lr){4-5}
 & \textbf{R-1} & \textbf{mAP} & \textbf{R-1} & \textbf{mAP} \\
\midrule
baseline  & 69.88 & 66.89 & 76.26& 80.37 \\
w/o HFFN   & 77.18 & 73.14 & 81.19 &  84.20 \\
\cellcolor{gray!15}w HFFN
        & \cellcolor{gray!15}78.88 & \cellcolor{gray!15}74.68
        & \cellcolor{gray!15}82.77 & \cellcolor{gray!15}85.44 \\
\bottomrule
\end{tabular}
\end{table}


\noindent\textbf{Feature distribution and t-SNE visualization.}~
We visualize the embedding quality using a DEEN model trained on SYSU-MM01, by extracting features from synthetic RGB--IR samples generated by +DiVE and + \method(Ours) (without fine-tuning the ReID model on synthetic data).
As shown in Fig.~\ref{fig:tsne} (top row), + \method(Ours) yields more compact intra-identity clusters and clearer inter-identity separation, together with reduced intra-class distances and increased inter-class margins. Similarly, the t-SNE (bottom row) plots show that + \method(Ours) aligns cross-modality features into more distinct and compact clusters. \li{need check here and figure caption}
This indicates that our synthesized paired data induces higher-quality, more identity-discriminative representations for cross-modality retrieval.

\noindent\textbf{Broader comparison.}~
For completeness, Table~\ref{tab:sota_sysu} reports a broader comparison against representative VI--ReID methods on SYSU-MM01 (without re-ranking).
By plugging our framework into the strong DEEN backbone, we obtain competitive performance under both all-search and indoor-search protocols, complementing the controlled +DiVE comparisons in Table~\ref{tab:ours_vs_dive} and Table~\ref{tab:DiVE_RCN}.

\begin{table}[t]
\centering
\caption{Broad comparison with representative VI--ReID methods on SYSU-MM01 without re-ranking. ``DEEN + \method(Ours)'' denotes plugging our framework into the DEEN backbone, evaluated under both all-search and indoor-search protocols.}
\label{tab:sota_sysu}
\resizebox{\linewidth}{!}{
\footnotesize
\setlength{\tabcolsep}{4pt} 
\begin{tabularx}{\columnwidth}{Xcccc}
\toprule
\multirow{2}{*}{Methods} & \multicolumn{2}{c}{All-Search} & \multicolumn{2}{c}{Indoor-Search} \\
\cmidrule(lr){2-3} \cmidrule(lr){4-5}
 & mAP & Rank-1 & mAP & Rank-1 \\
\midrule
PMT~\cite{pmt}           & 66.13 & 67.70 & 77.81 & 72.95 \\
MCLNet~\cite{mclnet}     & 61.98 & 65.40 & 76.58 & 72.56 \\
MAUM~\cite{maum}         & 68.79 & 71.68 & 81.94 & 76.90 \\
CAL~\cite{cal}           & 71.73 & 74.66 & 83.68 & 79.69 \\
SAAI (w/o AIM)~\cite{saai} & 71.81 & 75.29 & 84.60 & 81.59 \\
SEFL~\cite{sefl}         & 72.33 & 77.12 & 82.95 & 82.07 \\
PartMix~\cite{partmix}   & 74.62 & 77.78 & 84.38 & 81.52 \\
MID~\cite{mid}           & 59.40 & 60.27 & 70.12 & 64.86 \\
FMCNet~\cite{intro2}     & 62.51 & 66.34 & 74.09 & 68.15 \\
MPANet~\cite{mpanet}     & 68.24 & 70.58 & 80.95 & 76.74 \\
CMT~\cite{cmt}           & 68.57 & 71.88 & 79.91 & 76.90 \\
IDKL~\cite{idkl}         & 69.67 & 72.05 &  83.76 & 84.54 \\
protoHPE~\cite{protohpe} & 70.59 & 71.92 & 81.31 & 77.81 \\
MUN~\cite{mun}           & 73.81 & 76.24 & 82.06 & 79.42 \\
MSCLNet~\cite{msclnet}   & 71.64 & 76.99 & 81.17 & 78.49 \\
DEEN~\cite{llcm}         & 71.80 & 74.70 & 83.30 & 80.30 \\
CIFT~\cite{cift}         & 74.79 & 74.08 & 85.61 & 81.82 \\
DEEN+DiVE~\cite{dive}    & 74.96 & 79.07 & 85.90 & 82.98 \\
MixER~\cite{mixer}       & 71.22 & 75.04 & 84.06 & 85.82 \\
CSDN ~\cite{csdn}         & 73.00 & 76.70 & 86.80 & 84.5 \\
Pose2ID~\cite{pose2id} & 76.44 & 79.33 & 86.83 & 84.20 \\
\midrule
\rowcolor{gray!15}
\textbf{DEEN + \method(Ours)}     & \textbf{77.06} & \textbf{80.48} & \textbf{88.28} & \textbf{86.29} \\
\bottomrule
\end{tabularx}
}
\end{table}

\section{Conclusion}
\label{sec:conclusion}
We presented a diffusion-prior transfer framework for visible--infrared person re-identification that leverages diffusion knowledge through two complementary channels. The \emph{Pixel Channel} improves pixel-level supervision by generating pose-guided, identity-consistent cross-modality samples, while the \emph{Feature Channel} transfers diffusion priors at the representation level by aligning ReID embeddings with multi-level diffusion U-Net features filtered by a lightweight prior adapter. Extensive experiments on SYSU-MM01 and LLCM demonstrate that our approach consistently improves over DiVE-style augmentation across diverse ReID backbones, and notably achieves a ``fewer-but-better'' advantage where better ReID accuracy is obtained with fewer synthetic IR samples under matched augmentation protocols.

Our results suggest that diffusion models can contribute to VI--ReID beyond pixel-space generation, by providing transferable and identity-relevant priors that benefit discriminative feature learning. In future work, we will further strengthen feature-level prior transfer (e.g., more principled prior filtering and modality-invariant objectives), extend pose control to broader controllable factors such as viewpoint, occlusion, cloth, etc., and study lightweight alternatives that reduce training overhead while preserving gains.



\begin{thebibliography}{55}
\providecommand{\natexlab}[1]{#1}
\providecommand{\url}[1]{\texttt{#1}}
\expandafter\ifx\csname urlstyle\endcsname\relax
  \providecommand{\doi}[1]{doi: #1}\else
  \providecommand{\doi}{doi: \begingroup \urlstyle{rm}\Url}\fi

\bibitem[Alehdaghi et~al.(2025)Alehdaghi, Bhattacharya, Shamsolmoali, Cruz, and
  Granger]{mixer}
Alehdaghi, M., Bhattacharya, R., Shamsolmoali, P., Cruz, R.~M., and Granger, E.
\newblock From cross-modal to mixed-modal visible-infrared re-identification.
\newblock \emph{arXiv preprint arXiv:2501.13307}, 2025.

\bibitem[Bhunia et~al.(2023)Bhunia, Khan, Cholakkal, Anwer, Laaksonen, Shah,
  and Khan]{pose28}
Bhunia, A.~K., Khan, S., Cholakkal, H., Anwer, R.~M., Laaksonen, J., Shah, M.,
  and Khan, F.~S.
\newblock Person image synthesis via denoising diffusion model.
\newblock In \emph{Proceedings of the IEEE/CVF conference on computer vision
  and pattern recognition}, pp.\  5968--5976, 2023.

\bibitem[Brooks et~al.(2023)Brooks, Holynski, and
  Efros]{brooks2023instructpix2pix}
Brooks, T., Holynski, A., and Efros, A.~A.
\newblock Instructpix2pix: Learning to follow image editing instructions.
\newblock In \emph{Proceedings of the IEEE/CVF conference on computer vision
  and pattern recognition}, pp.\  18392--18402, 2023.

\bibitem[Cao et~al.(2019)Cao, Hidalgo, Simon, Wei, and Sheikh]{openpose}
Cao, Z., Hidalgo, G., Simon, T., Wei, S.-E., and Sheikh, Y.
\newblock Openpose: Realtime multi-person 2d pose estimation using part
  affinity fields.
\newblock \emph{IEEE transactions on pattern analysis and machine
  intelligence}, 43\penalty0 (1):\penalty0 172--186, 2019.

\bibitem[Dai et~al.(2025)Dai, Lu, and Li]{dive}
Dai, W., Lu, L., and Li, Z.
\newblock Diffusion-based synthetic data generation for visible-infrared person
  re-identification.
\newblock In \emph{Proceedings of the AAAI Conference on Artificial
  Intelligence}, volume~39, pp.\  11185--11193, 2025.

\bibitem[Deng et~al.(2025)Deng, Yuan, Schaefer, Zhou, Vogiatzis, Wang, and
  Fang]{dt4}
Deng, S., Yuan, K., Schaefer, G., Zhou, S., Vogiatzis, G., Wang, Y., and Fang,
  H.
\newblock A dual-aligned knowledge self-distillation framework for
  visible-infrared cross-modal person re-identification.
\newblock \emph{Knowledge-Based Systems}, pp.\  114525, 2025.

\bibitem[Fang et~al.(2023)Fang, Yang, and Fu]{saai}
Fang, X., Yang, Y., and Fu, Y.
\newblock Visible-infrared person re-identification via semantic alignment and
  affinity inference.
\newblock In \emph{Proceedings of the IEEE/CVF International Conference on
  computer vision}, pp.\  11270--11279, 2023.

\bibitem[Feng et~al.(2023)Feng, Wu, and Zheng]{sefl}
Feng, J., Wu, A., and Zheng, W.-S.
\newblock Shape-erased feature learning for visible-infrared person
  re-identification.
\newblock In \emph{Proceedings of the IEEE/CVF conference on computer vision
  and pattern recognition}, pp.\  22752--22761, 2023.

\bibitem[Fu et~al.(2024)Fu, Cui, Wang, Qi, and Ma]{dt5}
Fu, H., Cui, K., Wang, C., Qi, M., and Ma, H.
\newblock Mutual distillation learning for person re-identification.
\newblock \emph{IEEE Transactions on Multimedia}, 26:\penalty0 8981--8995,
  2024.

\bibitem[Gal et~al.(2022)Gal, Alaluf, Atzmon, Patashnik, Bermano, Chechik, and
  Cohen-Or]{textual_inversion}
Gal, R., Alaluf, Y., Atzmon, Y., Patashnik, O., Bermano, A.~H., Chechik, G.,
  and Cohen-Or, D.
\newblock An image is worth one word: Personalizing text-to-image generation
  using textual inversion.
\newblock \emph{arXiv preprint arXiv:2208.01618}, 2022.

\bibitem[Gao et~al.(2024)Gao, Chen, Wei, Wang, and Zhao]{dt6}
Gao, X., Chen, Z., Wei, J., Wang, R., and Zhao, Z.
\newblock Deep mutual distillation for unsupervised domain adaptation person
  re-identification.
\newblock \emph{IEEE Transactions on Multimedia}, 2024.

\bibitem[Han et~al.(2023)Han, Zhu, Deng, Song, and Xiang]{pose29}
Han, X., Zhu, X., Deng, J., Song, Y.-Z., and Xiang, T.
\newblock Controllable person image synthesis with pose-constrained latent
  diffusion.
\newblock In \emph{Proceedings of the IEEE/CVF International Conference on
  Computer Vision}, pp.\  22768--22777, 2023.

\bibitem[Hao et~al.(2021)Hao, Zhao, Ye, and Shen]{mclnet}
Hao, X., Zhao, S., Ye, M., and Shen, J.
\newblock Cross-modality person re-identification via modality confusion and
  center aggregation.
\newblock In \emph{Proceedings of the IEEE/CVF International conference on
  computer vision}, pp.\  16403--16412, 2021.

\bibitem[Hertz et~al.(2023)Hertz, Mokady, Tenenbaum, Aberman, Pritch, and
  Cohen-Or]{hertz2023prompt}
Hertz, A., Mokady, R., Tenenbaum, J., Aberman, K., Pritch, Y., and Cohen-Or, D.
\newblock Prompt-to-prompt image editing with cross-attention control.
\newblock In \emph{International Conference on Learning Representations
  (ICLR)}, 2023.

\bibitem[Hu et~al.(2022)Hu, Shen, Wallis, Allen-Zhu, Li, Wang, Wang, Chen,
  et~al.]{lora}
Hu, E.~J., Shen, Y., Wallis, P., Allen-Zhu, Z., Li, Y., Wang, S., Wang, L.,
  Chen, W., et~al.
\newblock Lora: Low-rank adaptation of large language models.
\newblock \emph{ICLR}, 1\penalty0 (2):\penalty0 3, 2022.

\bibitem[Huang et~al.(2023)Huang, Huang, and Wang]{ir4}
Huang, H., Huang, Y., and Wang, L.
\newblock Vi-diff: Unpaired visible-infrared translation diffusion model for
  single modality labeled visible-infrared person re-identification.
\newblock \emph{arXiv preprint arXiv:2310.04122}, 2023.

\bibitem[Huang et~al.(2022)Huang, Liu, Li, Zheng, and Zha]{mid}
Huang, Z., Liu, J., Li, L., Zheng, K., and Zha, Z.-J.
\newblock Modality-adaptive mixup and invariant decomposition for rgb-infrared
  person re-identification.
\newblock In \emph{Proceedings of the AAAI conference on artificial
  intelligence}, volume~36, pp.\  1034--1042, 2022.

\bibitem[Jiang et~al.(2022{\natexlab{a}})Jiang, Zhang, Liu, Qian, Zhang, and
  Wu]{cmt}
Jiang, K., Zhang, T., Liu, X., Qian, B., Zhang, Y., and Wu, F.
\newblock Cross-modality transformer for visible-infrared person
  re-identification.
\newblock In \emph{European conference on computer vision}, pp.\  480--496.
  Springer, 2022{\natexlab{a}}.

\bibitem[Jiang et~al.(2022{\natexlab{b}})Jiang, Zhang, Liu, Qian, Zhang, and
  Wu]{ir5}
Jiang, K., Zhang, T., Liu, X., Qian, B., Zhang, Y., and Wu, F.
\newblock Cross-modality transformer for visible-infrared person
  re-identification.
\newblock In \emph{European conference on computer vision}, pp.\  480--496.
  Springer, 2022{\natexlab{b}}.

\bibitem[Ju et~al.(2024)Ju, Zeng, Bian, Liu, and Xu]{ju2024pnpinversion}
Ju, X., Zeng, A., Bian, Y., Liu, S., and Xu, Q.
\newblock Pnp-inversion: Boosting diffusion-based image editing with 3 lines of
  code.
\newblock In \emph{International Conference on Learning Representations
  (ICLR)}, 2024.

\bibitem[Kim et~al.(2025)Kim, Yang, Oh, Kang, and Eom]{leveraging}
Kim, G., Yang, S., Oh, J., Kang, M., and Eom, C.
\newblock Leveraging prior knowledge of diffusion model for person search.
\newblock In \emph{Proceedings of the IEEE/CVF International Conference on
  Computer Vision}, pp.\  20301--20312, 2025.

\bibitem[Kim et~al.(2023)Kim, Kim, Park, Park, and Sohn]{partmix}
Kim, M., Kim, S., Park, J., Park, S., and Sohn, K.
\newblock Partmix: Regularization strategy to learn part discovery for
  visible-infrared person re-identification.
\newblock In \emph{Proceedings of the IEEE/CVF conference on computer vision
  and pattern recognition}, pp.\  18621--18632, 2023.

\bibitem[Li et~al.(2022)Li, Lu, Liu, Liu, Yin, Chu, Huang, Zhu, Zhao, and
  Yu]{cift}
Li, X., Lu, Y., Liu, B., Liu, Y., Yin, G., Chu, Q., Huang, J., Zhu, F., Zhao,
  R., and Yu, N.
\newblock Counterfactual intervention feature transfer for visible-infrared
  person re-identification.
\newblock In \emph{European conference on computer vision}, pp.\  381--398.
  Springer, 2022.

\bibitem[Liu et~al.(2024)Liu, Kim, Ren, and Liu]{dt10}
Liu, F., Kim, M., Ren, Z., and Liu, X.
\newblock Distilling clip with dual guidance for learning discriminative human
  body shape representation.
\newblock In \emph{Proceedings of the IEEE/CVF conference on computer vision
  and pattern recognition}, pp.\  256--266, 2024.

\bibitem[Liu et~al.(2022)Liu, Sun, Zhu, Pei, Yang, and Li]{maum}
Liu, J., Sun, Y., Zhu, F., Pei, H., Yang, Y., and Li, W.
\newblock Learning memory-augmented unidirectional metrics for cross-modality
  person re-identification.
\newblock In \emph{Proceedings of the IEEE/CVF conference on computer vision
  and pattern recognition}, pp.\  19366--19375, 2022.

\bibitem[Liu et~al.(2016)Liu, Luo, Qiu, Wang, and Tang]{deepfashion}
Liu, Z., Luo, P., Qiu, S., Wang, X., and Tang, X.
\newblock Deepfashion: Powering robust clothes recognition and retrieval with
  rich annotations.
\newblock In \emph{Proceedings of the IEEE conference on computer vision and
  pattern recognition}, pp.\  1096--1104, 2016.

\bibitem[Lu et~al.(2023)Lu, Zou, and Zhang]{pmt}
Lu, H., Zou, X., and Zhang, P.
\newblock Learning progressive modality-shared transformers for effective
  visible-infrared person re-identification.
\newblock In \emph{Proceedings of the AAAI conference on artificial
  intelligence}, volume~37, pp.\  1835--1843, 2023.

\bibitem[Meng et~al.(2021)Meng, He, Song, Song, Wu, Zhu, and
  Ermon]{meng2021sdedit}
Meng, C., He, Y., Song, Y., Song, J., Wu, J., Zhu, J.-Y., and Ermon, S.
\newblock Sdedit: Guided image synthesis and editing with stochastic
  differential equations.
\newblock \emph{arXiv preprint arXiv:2108.01073}, 2021.

\bibitem[Mokady et~al.(2023)Mokady, Hertz, Aberman, Pritch, and
  Cohen-Or]{mokady2023nulltext}
Mokady, R., Hertz, A., Aberman, K., Pritch, Y., and Cohen-Or, D.
\newblock Null-text inversion for editing real images using guided diffusion
  models.
\newblock In \emph{Proceedings of the IEEE/CVF conference on computer vision
  and pattern recognition}, pp.\  6038--6047, 2023.

\bibitem[Nguyen et~al.(2017)Nguyen, Hong, Kim, and Park]{regdb}
Nguyen, D.~T., Hong, H.~G., Kim, K.~W., and Park, K.~R.
\newblock Person recognition system based on a combination of body images from
  visible light and thermal cameras.
\newblock \emph{Sensors}, 17\penalty0 (3):\penalty0 605, 2017.

\bibitem[Ni et~al.(2023)Ni, Li, Gao, Shen, and Song]{dt11}
Ni, H., Li, Y., Gao, L., Shen, H.~T., and Song, J.
\newblock Part-aware transformer for generalizable person re-identification.
\newblock In \emph{Proceedings of the IEEE/CVF international conference on
  computer vision}, pp.\  11280--11289, 2023.

\bibitem[Qiu et~al.(2024)Qiu, Chen, Yan, Xue, Wang, and Zhu]{ir6}
Qiu, L., Chen, S., Yan, Y., Xue, J.-H., Wang, D.-H., and Zhu, S.
\newblock High-order structure based middle-feature learning for
  visible-infrared person re-identification.
\newblock In \emph{Proceedings of the AAAI Conference on Artificial
  Intelligence}, volume~38, pp.\  4596--4604, 2024.

\bibitem[Ren \& Zhang(2024{\natexlab{a}})Ren and Zhang]{idkl}
Ren, K. and Zhang, L.
\newblock Implicit discriminative knowledge learning for visible-infrared
  person re-identification.
\newblock In \emph{Proceedings of the IEEE/CVF Conference on Computer Vision
  and Pattern Recognition}, pp.\  393--402, 2024{\natexlab{a}}.

\bibitem[Ren \& Zhang(2024{\natexlab{b}})Ren and Zhang]{ir7}
Ren, K. and Zhang, L.
\newblock Implicit discriminative knowledge learning for visible-infrared
  person re-identification.
\newblock In \emph{Proceedings of the IEEE/CVF Conference on Computer Vision
  and Pattern Recognition}, pp.\  393--402, 2024{\natexlab{b}}.

\bibitem[Rombach et~al.(2022)Rombach, Blattmann, Lorenz, Esser, and
  Ommer]{diffusion}
Rombach, R., Blattmann, A., Lorenz, D., Esser, P., and Ommer, B.
\newblock High-resolution image synthesis with latent diffusion models.
\newblock In \emph{Proceedings of the IEEE/CVF conference on computer vision
  and pattern recognition}, pp.\  10684--10695, 2022.

\bibitem[Wang et~al.(2019)Wang, Zhang, Cheng, Liu, Yang, and Hou]{align_gan}
Wang, G., Zhang, T., Cheng, J., Liu, S., Yang, Y., and Hou, Z.
\newblock Rgb-infrared cross-modality person re-identification via joint pixel
  and feature alignment.
\newblock In \emph{Proceedings of the IEEE/CVF international conference on
  computer vision}, pp.\  3623--3632, 2019.

\bibitem[Wei et~al.(2018)Wei, Zhang, Gao, and Tian]{MSMT17}
Wei, L., Zhang, S., Gao, W., and Tian, Q.
\newblock Person transfer gan to bridge domain gap for person
  re-identification.
\newblock In \emph{Proceedings of the IEEE conference on computer vision and
  pattern recognition}, pp.\  79--88, 2018.

\bibitem[Wu et~al.(2017)Wu, Zheng, Yu, Gong, and Lai]{sysu}
Wu, A., Zheng, W.-S., Yu, H.-X., Gong, S., and Lai, J.
\newblock Rgb-infrared cross-modality person re-identification.
\newblock In \emph{Proceedings of the IEEE international conference on computer
  vision}, pp.\  5380--5389, 2017.

\bibitem[Wu et~al.(2023)Wu, Liu, Su, Shi, and Tang]{cal}
Wu, J., Liu, H., Su, Y., Shi, W., and Tang, H.
\newblock Learning concordant attention via target-aware alignment for
  visible-infrared person re-identification.
\newblock In \emph{Proceedings of the IEEE/CVF international conference on
  computer vision}, pp.\  11122--11131, 2023.

\bibitem[Wu et~al.(2021)Wu, Dai, Chen, Lin, Wu, Huang, Zhong, and Ji]{mpanet}
Wu, Q., Dai, P., Chen, J., Lin, C.-W., Wu, Y., Huang, F., Zhong, B., and Ji, R.
\newblock Discover cross-modality nuances for visible-infrared person
  re-identification.
\newblock In \emph{Proceedings of the IEEE/CVF conference on computer vision
  and pattern recognition}, pp.\  4330--4339, 2021.

\bibitem[Yang et~al.(2022)Yang, Huang, Hu, Li, Lv, and Peng]{ir8}
Yang, M., Huang, Z., Hu, P., Li, T., Lv, J., and Peng, X.
\newblock Learning with twin noisy labels for visible-infrared person
  re-identification.
\newblock In \emph{Proceedings of the IEEE/CVF conference on computer vision
  and pattern recognition}, pp.\  14308--14317, 2022.

\bibitem[Ye et~al.(2021{\natexlab{a}})Ye, Ruan, Du, and Shou]{caj}
Ye, M., Ruan, W., Du, B., and Shou, M.~Z.
\newblock Channel augmented joint learning for visible-infrared recognition.
\newblock In \emph{Proceedings of the IEEE/CVF International Conference on
  Computer Vision (ICCV)}, pp.\  13567--13576, October 2021{\natexlab{a}}.

\bibitem[Ye et~al.(2021{\natexlab{b}})Ye, Shen, Lin, Xiang, Shao, and Hoi]{agw}
Ye, M., Shen, J., Lin, G., Xiang, T., Shao, L., and Hoi, S.~C.
\newblock Deep learning for person re-identification: A survey and outlook.
\newblock \emph{IEEE transactions on pattern analysis and machine
  intelligence}, 44\penalty0 (6):\penalty0 2872--2893, 2021{\natexlab{b}}.

\bibitem[Yu et~al.(2023)Yu, Cheng, Peng, Liu, and Zhao]{mun}
Yu, H., Cheng, X., Peng, W., Liu, W., and Zhao, G.
\newblock Modality unifying network for visible-infrared person
  re-identification.
\newblock In \emph{Proceedings of the IEEE/CVF international conference on
  computer vision}, pp.\  11185--11195, 2023.

\bibitem[Yu et~al.(2025{\natexlab{a}})Yu, Dong, Zhu, Peng, and Tao]{csdn}
Yu, X., Dong, N., Zhu, L., Peng, H., and Tao, D.
\newblock Clip-driven semantic discovery network for visible-infrared person
  re-identification.
\newblock \emph{IEEE Transactions on Multimedia}, 2025{\natexlab{a}}.

\bibitem[Yu et~al.(2025{\natexlab{b}})Yu, Fan, Zhang, Wang, Chen, Yu, and
  Peng]{intro_diff1}
Yu, X., Fan, C., Zhang, Z., Wang, Y., Chen, C., Yu, T., and Peng, Y.
\newblock Identity-aware infrared person image generation and re-identification
  via controllable diffusion model.
\newblock \emph{Pattern Recognition}, 165:\penalty0 111561, 2025{\natexlab{b}}.

\bibitem[Yuan et~al.(2025)Yuan, Zhang, Ma, Zhang, and Niu]{pose2id}
Yuan, C., Zhang, G., Ma, C., Zhang, T., and Niu, G.
\newblock From poses to identity: Training-free person re-identification via
  feature centralization.
\newblock In \emph{Proceedings of the Computer Vision and Pattern Recognition
  Conference}, pp.\  24409--24418, 2025.

\bibitem[Zhang et~al.(2023{\natexlab{a}})Zhang, Zhang, and Tan]{protohpe}
Zhang, G., Zhang, Y., and Tan, Z.
\newblock Protohpe: Prototype-guided high-frequency patch enhancement for
  visible-infrared person re-identification.
\newblock In \emph{Proceedings of the 31st ACM International Conference on
  Multimedia}, pp.\  944--954, 2023{\natexlab{a}}.

\bibitem[Zhang et~al.(2023{\natexlab{b}})Zhang, Rao, and Agrawala]{controlNet}
Zhang, L., Rao, A., and Agrawala, M.
\newblock Adding conditional control to text-to-image diffusion models.
\newblock In \emph{Proceedings of the IEEE/CVF international conference on
  computer vision}, pp.\  3836--3847, 2023{\natexlab{b}}.

\bibitem[Zhang et~al.(2022{\natexlab{a}})Zhang, Lai, Liu, Huang, and
  Han]{intro2}
Zhang, Q., Lai, C., Liu, J., Huang, N., and Han, J.
\newblock Fmcnet: Feature-level modality compensation for visible-infrared
  person re-identification.
\newblock In \emph{Proceedings of the IEEE/CVF conference on computer vision
  and pattern recognition}, pp.\  7349--7358, 2022{\natexlab{a}}.

\bibitem[Zhang \& Wang(2023{\natexlab{a}})Zhang and Wang]{ir12}
Zhang, Y. and Wang, H.
\newblock Diverse embedding expansion network and low-light cross-modality
  benchmark for visible-infrared person re-identification.
\newblock In \emph{Proceedings of the IEEE/CVF conference on computer vision
  and pattern recognition}, pp.\  2153--2162, 2023{\natexlab{a}}.

\bibitem[Zhang \& Wang(2023{\natexlab{b}})Zhang and Wang]{llcm}
Zhang, Y. and Wang, H.
\newblock Diverse embedding expansion network and low-light cross-modality
  benchmark for visible-infrared person re-identification.
\newblock In \emph{Proceedings of the IEEE/CVF conference on computer vision
  and pattern recognition}, pp.\  2153--2162, 2023{\natexlab{b}}.

\bibitem[Zhang et~al.(2022{\natexlab{b}})Zhang, Zhao, Kang, and Shen]{msclnet}
Zhang, Y., Zhao, S., Kang, Y., and Shen, J.
\newblock Modality synergy complement learning with cascaded aggregation for
  visible-infrared person re-identification.
\newblock In \emph{European conference on computer vision}, pp.\  462--479.
  Springer, 2022{\natexlab{b}}.

\bibitem[Zheng et~al.(2015)Zheng, Shen, Tian, Wang, Wang, and Tian]{market1501}
Zheng, L., Shen, L., Tian, L., Wang, S., Wang, J., and Tian, Q.
\newblock Scalable person re-identification: A benchmark.
\newblock In \emph{Proceedings of the IEEE international conference on computer
  vision}, pp.\  1116--1124, 2015.

\bibitem[Zhu et~al.(2024)Zhu, Peng, and Yan]{dt14}
Zhu, W., Peng, B., and Yan, W.~Q.
\newblock Dual knowledge distillation on multiview pseudo labels for
  unsupervised person re-identification.
\newblock \emph{IEEE Transactions on Multimedia}, 26:\penalty0 7359--7371,
  2024.

\end{thebibliography}
\end{document}